\documentclass{article}

\PassOptionsToPackage{numbers, compress}{natbib}

\usepackage[preprint]{neurips_2026}

\usepackage[utf8]{inputenc} % allow utf-8 input
\usepackage[T1]{fontenc}    % use 8-bit T1 fonts
\usepackage{hyperref}
\hypersetup{hidelinks,pdftitle={EnergyGradMem: Learning an Energy Function for Test-Time Memory Writing},pdfauthor={Matvey Kairov, Ivan Rodkin, Mikhail Burtsev, Yuri Kuratov}}       % hyperlinks
\usepackage{url}            % simple URL typesetting
\usepackage{booktabs}       % professional-quality tables
\usepackage{amsfonts}       % blackboard math symbols
\usepackage{nicefrac}       % compact symbols for 1/2, etc.
\usepackage{microtype}      % microtypography
\usepackage{xcolor}         % colors
\usepackage{multicol}
\usepackage{multirow}
\usepackage{graphicx}
\usepackage{amsmath}
\usepackage{amssymb}
\usepackage{mathtools}
\usepackage{xcolor}
\usepackage{xspace}
\usepackage{subcaption}
\usepackage{placeins}
\usepackage{float}
\usepackage{wrapfig}

\newcommand{\method}{\textsc{EnergyGradMem}\xspace}
\newcommand{\gradmem}{\textsc{GradMem}\xspace}

\newcommand{\writephase}{\textsc{Write}\xspace}
\newcommand{\readphase}{\textsc{Read}\xspace}

\title{EnergyGradMem: Learning an Energy Function for Test-Time Memory Writing}

\author{%
  Matvey Kairov$^{1,2}$ \quad Ivan Rodkin$^3$ \quad
  Mikhail Burtsev$^4$ \quad Yuri Kuratov$^1$ \\[0.4em]
  {\normalfont\small $^1$AXXX, Cognitive AI Systems Lab, Moscow, Russia} \\
  {\normalfont\small $^2$MIRAI, Moscow, Russia \quad $^3$MBZUAI, Abu Dhabi, UAE} \\
  {\normalfont\small $^4$London Institute for Mathematical Sciences, London, UK} \\
  {\normalfont\texttt{\{kairov,kuratov\}@cogailab.com}}
}

\begin{document}

\maketitle

\begin{abstract}
Compressing context into a compact memory state lets a language model answer future queries without retaining or reprocessing the original context. \gradmem constructs such memories by test-time optimization of a fixed context-reconstruction objective chosen \textit{a priori}. We introduce \method, which instead learns a query-independent energy function from downstream supervision. Given a new context, it minimizes this energy by updating only the memory state, with model parameters fixed; subsequent predictions use only the memory state and query. On multi-query associative recall, learned-energy writing matches reconstruction's near-perfect token accuracy for up to 32 key--value pairs, but fixed-step training yields less reliable recall at 64 pairs. We analyze energy and downstream-loss landscapes over memory states to examine when energy descent improves retrieval. Sampling WRITE steps and learning rates during training produces smoother energy landscapes and stronger alignment between the energy and downstream-loss gradients. 
At 64 pairs, sampling improves retrieval over the standard fixed-step recipe, with further gains from additional energy minimization steps at test time.
% At 64 pairs, sampling outperforms the vanilla training recipe and enables test-time extrapolation to additional inner updates, surpassing \gradmem trained with 2 steps on exact match.
\end{abstract}

\section{Introduction}

Many language model applications repeatedly query the same context~\citep{lewis2020rag,scbench}. Rather than re-processing or retaining the full context for every query, we seek a compact, reusable memory state: the model processes the context during the \writephase phase and answers subsequent queries during the \readphase phase without access to the original context. Recent context-distillation methods instantiate this idea in different forms. Cartridges train compact KV caches through self-study on synthetic QA pairs~\citep{eyuboglu2025cartridges}; Deep Context Distillation trains plug-and-play LoRA knowledge modules to match a context-conditioned teacher~\citep{caccia2025deepcontext}; and Doc-to-LoRA amortizes context distillation with a hypernetwork that produces an adapter in one forward pass~\citep{charakorn2026doctolora}. These approaches reduce the cost of repeatedly consuming a context, but they rely on a predefined distillation objective and some require document-specific optimization or generation of synthetic data.

By contrast, \gradmem constructs memory directly from each context using \emph{per-sample test-time optimization}~\citep{kuratov2026gradmem}. It treats representations of dedicated memory tokens as a writable state and performs gradient descent on a self-supervised context-reconstruction loss, requiring no synthetic question--answer pairs for a new context. With this simple objective, \gradmem successfully constructs compact memories, demonstrating that reconstruction is an effective signal for gradient-based writing. However, its WRITE objective is fixed \textit{a priori} as context reconstruction rather than end-task utility, and therefore need not be optimal for the downstream task.

We propose \method\footnote{Code is available at \url{https://github.com/yurakuratov/gradmem/tree/exp/ebgradmem_losses}.}, which replaces this pre-specified reconstruction loss with a learned, query-independent energy $E_\phi(\mathcal{M},C)$ over a context--memory pair. At test time, given only $C$, WRITE takes $K$ gradient steps on $\mathcal{M}$ to produce $\mathcal{M}_K$ for future queries.

Energy-minimizing neural memory dynamics date to Hopfield networks and dense associative memories, which retrieve stored patterns as attractors~\citep{hopfield1982neural,krotov2016dense}, and have been subsequently connected to Transformers: the update rule of continuous modern Hopfield networks is equivalent to softmax attention~\citep{ramsauer2021hopfield}, while successive iterations of the recurrent Energy Transformer block decrease a global energy over token states~\citep{hoover2023energy}. More closely related, Energy-Based Transformers (EBTs) use a Transformer to parameterize a learned energy over input--prediction pairs and refine candidate predictions by gradient descent at inference time~\citep{gladstone2025ebt}. We apply the energy-based inference principle to memory formation: \method uses learned energy to write a compact memory state that is reused for subsequent queries after context removal.
Unlike Energy Transformers and EBTs, whose predictions have observed training targets, \method has no target memory state. Instead, a downstream prediction loss supervises the memory through inner gradient updates. This connects \method to learned-loss approaches based on model-agnostic meta-learning (MAML)~\citep{finn2017model}, such as ML$^3$~\citep{bechtle2021meta} and MeTAL~\citep{baik2021metal}, which learn an inner-loop loss through outer-loop performance. Other MAML-based memory architectures optimize layer-local objectives to encode associations into fast weights~\citep{sun2024learning,behrouz2026titans}. In contrast, \method learns a model-level objective that coordinates memory updates across layers without a prescribed form of the stored associations.

\textbf{Contributions:}
We (i) introduce \method, which replaces \gradmem's reconstruction objective with an energy learned through downstream prediction loss;
(ii) compare learned-energy and reconstruction-based writing on multi-query associative recall (MQAR); and (iii) analyze energy and downstream-loss landscapes over memory states and show that sampling update counts and learning rates during training enables useful test-time refinement beyond the trained step range.

\section{Background and Method}

\subsection{Background: GradMem and Gradient-Based Memory Writing}
Following~\cite{kuratov2026gradmem}, we split each example into context $C$, query $Q$, and target $Y$. A model with parameters $\theta$ represents $C$ using an example-specific memory $\mathcal{M}\in\mathbb{R}^{m\times d}$ comprising $m$ writable prefix vectors, or \emph{memory tokens}, initialized from a shared meta-learned state $\mathcal{M}_0$. \gradmem writes this memory by minimizing autoregressive context reconstruction:
\vspace{-0.2em}
$$
  \mathcal{L}_{\mathrm{rec}}(\mathcal{M};C)
  = -\sum_{i=1}^{|C|}\log p_\theta(c_i\mid \mathcal{M},c_{<i}),
  \qquad
  \mathcal{M}_{k+1}=\mathcal{M}_k-\alpha\nabla_{\mathcal{M}_k}\mathcal{L}_{\mathrm{rec}}(\mathcal{M}_k;C).
  \label{eq:gradmem}
$$
\vspace{-1em}
The outer objective is target cross-entropy after context removal:
\vspace{-0.5em}

$$
  \mathcal{L}_{\mathrm{read}}
  = -\log p_\theta(Y\mid \mathcal{M}_K,Q).
  \label{eq:outer}
$$
\vspace{-1.5em}

Training differentiates through the $K$ inner updates. It therefore learns not only a decoder, but also an initialization and representation for which a small number of gradient steps acts as a \writephase operation.

\vspace{-1em}
\subsection{EnergyGradMem: Learning the Memory-Writing Objective}

\begin{figure}[h]
    \centering
    \includegraphics[width=0.85\linewidth]{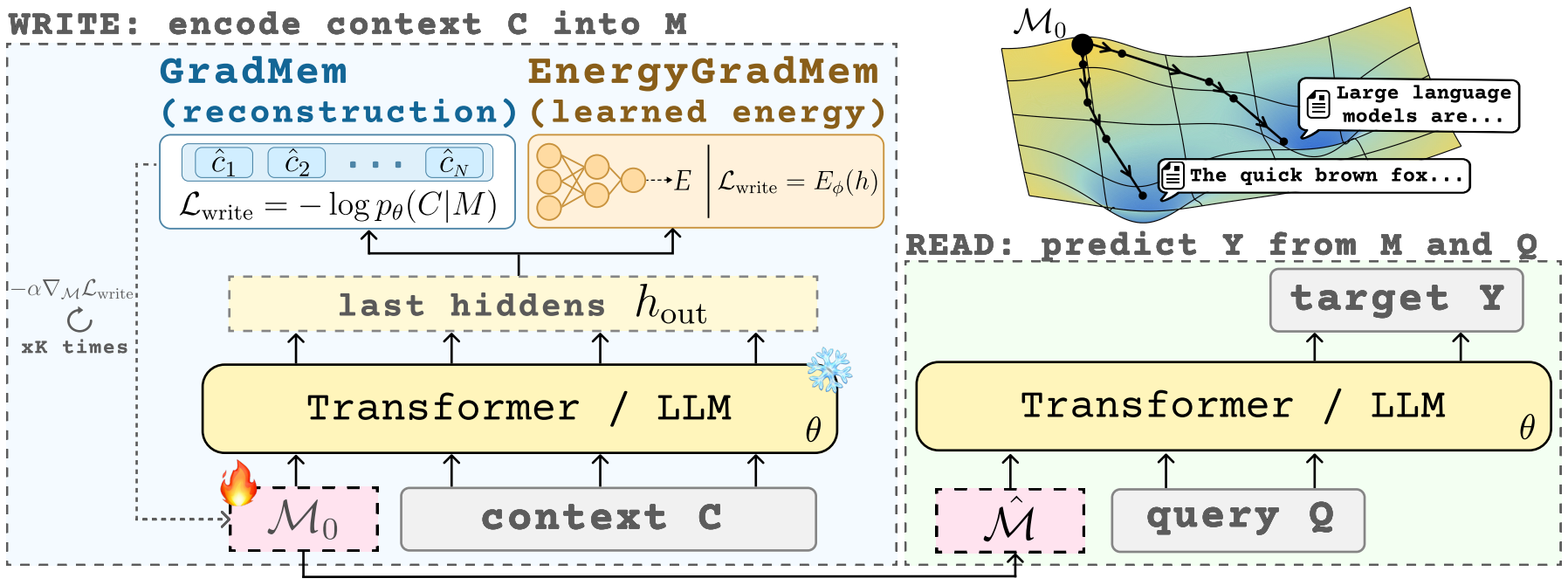}
    \caption{\textbf{\method} replaces \gradmem's reconstruction loss with a learned context-only energy $E_{\phi}(\mathcal{M},C)$. At inference, WRITE uses neither queries nor targets; downstream targets supervise meta-training through the WRITE updates.}
    \label{fig:ebgradmem}
    \vspace{-0.2in}
\end{figure}

Let $h_{\theta,i}(\mathcal{M},C)$ denote the Transformer's final-layer hidden state at context position $i$ when conditioned on memory $\mathcal{M}$. With $|C|$ denoting the number of non-padding context positions, we define a learned energy
\vspace{-0.2em}
$$
  E_{\phi}(\mathcal{M},C)
  = \frac{1}{|C|}\sum_{i=1}^{|C|}
  e_\phi\!\left(h_{\theta,i}(\mathcal{M},C)\right),
  \label{eq:energy}
$$
The energy head $e_\phi$ is a two-layer MLP: $e_\phi(h)=\operatorname{softplus}\!\left(W_2\operatorname{SiLU}\!\left(W_1\operatorname{LN}(h)\right)\right)$. \method (Figure~\ref{fig:ebgradmem}) updates the memory state by
$$
  \mathcal{M}_{k+1}=\mathcal{M}_k-\alpha\nabla_{\mathcal{M}_k} E_\phi(\mathcal{M}_k,C).
  \label{eq:energy-update}
$$  
The energy is query-independent and requires no targets during inference-time \writephase. As in \gradmem, its \writephase stops after $K$ steps. During meta-training, $(\theta,\phi,\mathcal{M}_0)$ are jointly learned by differentiating the supervised $\mathcal{L}_{\mathrm{read}}$ through these updates. At inference, model parameters are fixed and only the memory state is updated. Thus, the WRITE objective is context-only at inference, while the complete training procedure is supervised.

\section{Experiments and Results}

\subsection{Multi-Query Associative Recall (MQAR)}

We evaluate memory writing using a dense variant of multi-query associative recall (MQAR) from Zoology~\citep{arora2023zoology}. Each example contains $N$ distinct one-token key--value pairs: $C = k_1v_1k_2v_2\cdots k_Nv_N.$ We omit the original length sampling and filler tokens, so the input consists only of concatenated key--value pairs followed by query keys, and we sample the query order uniformly. Every key is queried exactly once, and the targets are the corresponding one-token values; thus, every association in the context must be retrieved. We report token accuracy and all-query exact match (EM). Token accuracy averages correctness over all individual query positions. All-query EM is the fraction of examples for which all $N$ queried values are predicted correctly.

Unlike \gradmem's reconstruction objective, \method must learn a WRITE signal through downstream supervision. It achieves near-perfect token accuracy at $N=8$, $16$, and $32$ (Table~\ref{tab:kv_retrieval}), establishing that reconstruction is not necessary for effective gradient-written memory on these tasks. These settings are largely saturated and provide limited evidence for distinguishing the objectives.

At $N=64$, \method falls behind \gradmem at every reported $K$. With $K=2$, it reaches $92.3\%$ token accuracy and $1.1\%$ EM, versus $99.9\%$ and $94.3\%$ for \gradmem. With $K=5$, the corresponding figures are $99.0\%/55.2\%$ versus $100.0\%/99.1\%$; the N64 \method run also uses intermediate READ supervision with coefficient $0.1$ (defined in Section~\ref{sec:memory_landscape}; setup in Appendix~\ref{sec:app_a}). EM measures complete recovery of the association set. Under independent per-query correctness with probability $p$, expected EM is $p^N$; for example, $0.99^{64}\approx52.6\%$. A large accuracy--EM gap is therefore compatible with compounding small per-query error rates, rather than a separate failure mode.

\begin{table*}[!ht]
  \caption{MQAR token accuracy and all-query exact match (EM) as the number of key--value pairs increases (mean $\pm$ std over 3 runs). All-query exact match requires every queried value in an example to be correct. \textbf{Upper bound:} Transformer with full KV-cache retains all past activations; Mamba maintains a state in every layer. GradMem and EnergyGradMem use the same backbone and $m{=}8$ memory vectors. $\dagger$: intermediate \readphase supervision is used only for \method at $K=5$. Dashes denote unreported results. Details on experimental setup are available in Appendix~\ref{sec:app_a}.}
  \label{tab:kv_retrieval}
  \vspace{-0.1in}
  \begin{center}
    \begin{small}
      \begin{sc}
    \resizebox{\linewidth}{!}{
\begin{tabular}{lcccccccc}
\toprule
& \multicolumn{8}{c}{Number of KV-pairs} \\
& \multicolumn{2}{c}{8} & \multicolumn{2}{c}{16} & \multicolumn{2}{c}{32} & \multicolumn{2}{c}{64} \\
Model & Acc. & EM & Acc. & EM & Acc. & EM & Acc. & EM \\
\midrule
Transformer: $\mathcal{M}$=KV-cache & 99.9{\tiny$\pm$0.0} & 99.0{\tiny$\pm$0.0} & 99.9{\tiny$\pm$0.0} & 99.1{\tiny$\pm$0.1} & 100.0{\tiny$\pm$0.0} & 99.3{\tiny$\pm$0.4} & 100.0{\tiny$\pm$0.0} & 99.3{\tiny$\pm$0.1} \\

Mamba: $\mathcal{M}$=per-layer recurrent state & 99.9{\tiny$\pm$0.0} & 99.0{\tiny$\pm$0.0} & 99.8{\tiny$\pm$0.0} & 97.6{\tiny$\pm$0.7} & 99.9{\tiny$\pm$0.0} & 97.2{\tiny$\pm$0.4} & 99.9{\tiny$\pm$0.0} & 94.8{\tiny$\pm$0.2} \\
\midrule
GradMem: $\mathcal{M}$=8 mem vectors & 99.9{\tiny$\pm$0.0} & 99.0{\tiny$\pm$0.1} & 99.9{\tiny$\pm$0.0} & 99.1{\tiny$\pm$0.0} & 99.9{\tiny$\pm$0.0} & 97.0{\tiny$\pm$1.0} & 99.3{\tiny$\pm$0.1} & 66.5{\tiny$\pm$4.7} \\
\hfill x2 memory updates & 99.9{\tiny$\pm$0.0} & 99.2{\tiny$\pm$0.2} & 99.9{\tiny$\pm$0.0} & 99.0{\tiny$\pm$0.0} & 100.0{\tiny$\pm$0.0} & 99.1{\tiny$\pm$0.1} & 99.9{\tiny$\pm$0.0} & 94.3{\tiny$\pm$1.0} \\
\hfill x5 memory updates & -- & -- & -- & -- & 100.0{\tiny$\pm$0.0} & 99.5{\tiny$\pm$0.3} & 100.0{\tiny$\pm$0.0} & 99.1{\tiny$\pm$0.0}\\
\midrule
EnergyGradMem & 99.9{\tiny$\pm$0.1} & 99.5{\tiny$\pm$0.4} & 99.9{\tiny$\pm$0.0} & 98.2{\tiny$\pm$0.8} & 99.9{\tiny$\pm$0.0} & 98.0{\tiny$\pm$0.1} & 73.6{\tiny$\pm$7.3} & 0.0{\tiny$\pm$0.0} \\
\hfill x2 memory updates & 99.9{\tiny$\pm$0.1} & 99.5{\tiny$\pm$0.4} & 99.9{\tiny$\pm$0.0} & 99.1{\tiny$\pm$0.1} & 99.8{\tiny$\pm$0.0} & 94.0{\tiny$\pm$0.2} & 92.3{\tiny$\pm$0.6} & 1.1{\tiny$\pm$0.4} \\
\hfill $\dagger$ x5 memory updates & -- & -- & -- & -- & 100.0{\tiny$\pm$0.0} & 98.7{\tiny$\pm$0.2} & 99.0{\tiny$\pm$0.3} & 55.2{\tiny$\pm$8.7} \\
\bottomrule
\end{tabular}
}
\end{sc}
\end{small}
\end{center}
\vspace{-0.2in}
\end{table*}

\subsection{Exploring the Energy Landscape}
\label{sec:memory_landscape}
\vspace{-0.5em}

Unlike reconstruction-based writing, learned-energy writing does not consistently improve as the number of inner steps $K$ used at \writephase during training increases. On MQAR with 32 key--value pairs, the model trained with $K=2$ has the lowest EM among the three \method configurations. The gap becomes more pronounced at 64 pairs, where the models trained with fewer than five \writephase steps achieve very low EM. We therefore investigate three training variants aimed at improving retrieval quality and generalization beyond the inner-loop hyperparameters used during training.

\vspace{-0.3em}
\textbf{Intermediate \readphase supervision (iREAD).}
To provide supervision at intermediate memory states, we additionally evaluate the \readphase loss after intermediate WRITE updates. Let $\ell_k(\alpha)$ denote the \readphase loss evaluated using memory after $k$ WRITE steps with inner learning rate $\alpha$. We define
\vspace{-0.5em}
\[
    \mathcal{L}_{\mathrm{iread}}
    =\frac{1}{H_K}\sum_{k=1}^{K}
    \frac{\ell_k(\alpha)}{K-k+1},
    \qquad H_K=\sum_{j=1}^{K}\frac1j,
\]
\vspace{-0.8em}
\[
    \mathcal{L}_{\mathrm{meta}}
    =\ell_K(\alpha)
    +\lambda_{\mathrm{ir}}\mathcal{L}_{\mathrm{iread}}.
\]
We use iREAD when training \method on 32 and 64 key--value pairs with $K=5$, with the aim of stabilizing meta-training through longer WRITE trajectories.

\textbf{Sampling \writephase steps and learning rates.}
We try varying the number of \writephase steps and the inner learning rate during training to expose the model to different optimization trajectories:
% \vspace{-0.2em}
\[
    K\sim\operatorname{Uniform}
    \{K_{\min},\ldots,K_{\max}\},
    \qquad
    \log\alpha\sim\operatorname{Uniform}
    (\log\alpha_{\min},\log\alpha_{\max}).
\]
\vspace{-1em}\\
The sampled $\alpha$ is held fixed across all WRITE steps for a context. We apply the READ loss only to the final memory after the sampled number of steps, without an additional intermediate READ term.

In our experiments, $K_{\min}=1$, $K_{\max}=4$, $\alpha_{\min}=0.1$ and $\alpha_{\max}=2.5$. Our reference evaluation setting is $K=2$ and $\alpha=0.4$. To reduce meta-training costs, when $K>2$, \writephase meta-gradients are propagated only through the last two updates.

\vspace{-0.8em}
\paragraph{Energy shaping.}
Meta-training through WRITE encourages good \readphase performance after $K$ steps, but does not explicitly align energy values or minima with $\mathcal{L}_\mathrm{read}$. We therefore augment the training objective with ranking and anchor losses. For each context, we treat the written memory as a positive state:
\vspace{-0.2em}
\[
    \mathcal{M}_i^+
    =\operatorname{stopgrad}\!\left(
    \operatorname{Write}_{\theta,\phi}
    (C_i,\mathcal{M}_0)\right).
\]
\vspace{-0.2em}
Negative memories $\mathcal{M}_{i,s}^{-}$ are constructed by batch permutation, interpolation between matched and mismatched memories, and sampling random directions at the same distance from $\mathcal{M}_0$. For a batch of $B$ examples and negative types $s\in\mathcal{S}$, we use

\vspace{-1.5em}
\begin{equation*}
\begin{gathered}
\mathcal{L}_{\mathrm{rank}}
    =
    \frac{1}{|\mathcal{S}|}
    \sum_{s\in\mathcal{S}}
    \frac{1}{B}\sum_{i=1}^{B}
    \operatorname{softplus}\!\left(
        \frac{
            E_{\phi}(\mathcal{M}_i^+,C_i)
            -
            E_{\phi}(\mathcal{M}_{i,s}^-,C_i)
            + m
        }{\tau}
    \right).
\\
\mathcal{L}_{\mathrm{anchor}}
    =
    \frac{1}{1+|\mathcal{S}|}
    \left[
        \frac{1}{B}\sum_{i=1}^{B}
        E_{\phi}(\mathcal{M}_i^+,C_i)^2
        +
        \sum_{s\in\mathcal{S}}
        \frac{1}{B}\sum_{i=1}^{B}
        E_{\phi}(\mathcal{M}_{i,s}^-,C_i)^2
    \right].
\\
\mathcal{L}_{\mathrm{shaping}}
=\mathcal{L}_{\mathrm{read}}+0.01\mathcal{L}_{\mathrm{rank}}
+0.001\mathcal{L}_{\mathrm{anchor}}.
\end{gathered}
\end{equation*}
\vspace{-1em}

Ranking encourages lower energy for written memories than for negative memories, while the anchor penalizes energy magnitude. Neither term uses the READ losses of the candidate memories or directly enforces alignment with the task loss.

\begin{wraptable}{r}{0.50\textwidth}
\vspace{-1.5em}
    \small
    \centering
    \caption{Token accuracy and exact match (EM) for
    EnergyGradMem variants at 64 pairs with $K=2$.}
    \label{tab:losses_results}
    \resizebox{\linewidth}{!}{%
        \begin{tabular}{lcc}
            \toprule
            Method & Token Accuracy (\%) & EM (\%) \\
            \midrule
            EnergyGradMem (from Table~\ref{tab:kv_retrieval})
                & $92.3\,{\scriptstyle\pm 0.6}$
                & $1.1\,{\scriptstyle\pm 0.4}$ \\
            EnergyGradMem (iREAD)
                & $91.8\,{\scriptstyle\pm 0.6}$
                & $0.8\,{\scriptstyle\pm 0.4}$ \\
            EnergyGradMem (sampling)
                & $97.2\,{\scriptstyle\pm 0.4}$
                & $18.6\,{\scriptstyle\pm 4.4}$ \\
            EnergyGradMem (shaping)
                & $90.5\,{\scriptstyle\pm 0.4}$
                & $0.3\,{\scriptstyle\pm 0.1}$ \\
            \bottomrule
        \end{tabular}%
    }
    \vspace{-2em}
\end{wraptable}

\textbf{Energy as an optimization objective.}
We test the performance of these training recipes by using them to train \method on the N64 MQAR task with $K=2$ (and $K=1\dots4$ for sampling, with second-order differentiation limited to the last $2$ updates). Sampling achieves the highest increase in EM compared to standard training, with further extrapolation of $K$ to $K=6$ at test-time improving EM to $96.9\%$, which beats the best EM for \gradmem trained with $K=2$ (Figure~\ref{fig:stats_analysis}a). Notably, this improvement is achieved without extra compute during training compared to vanilla training (Appendix~\ref{app:double_bwd_cost}).
% We train all three EnergyGradMem variants on 64 key–value pairs starting from a 32-pair checkpoint. Among the three variants, sampling achieves the highest EM of $18.57\%$ at $K=2$ (Table~\ref{tab:losses_results}). Increasing the number of WRITE steps at test time further improves EM to $96.85\%$ at $K=2$, exceeding the $94.3\%$ achieved by GradMem trained and evaluated with $K=2$ (Appendix~\ref{sec:app_b}).

\begin{figure}[H]
    \centering
    \begin{tabular}{@{}c@{\hspace{0.01\linewidth}}c@{}}
        (a) &
        \begin{minipage}[c]{0.7\linewidth}
            \includegraphics[width=\linewidth]{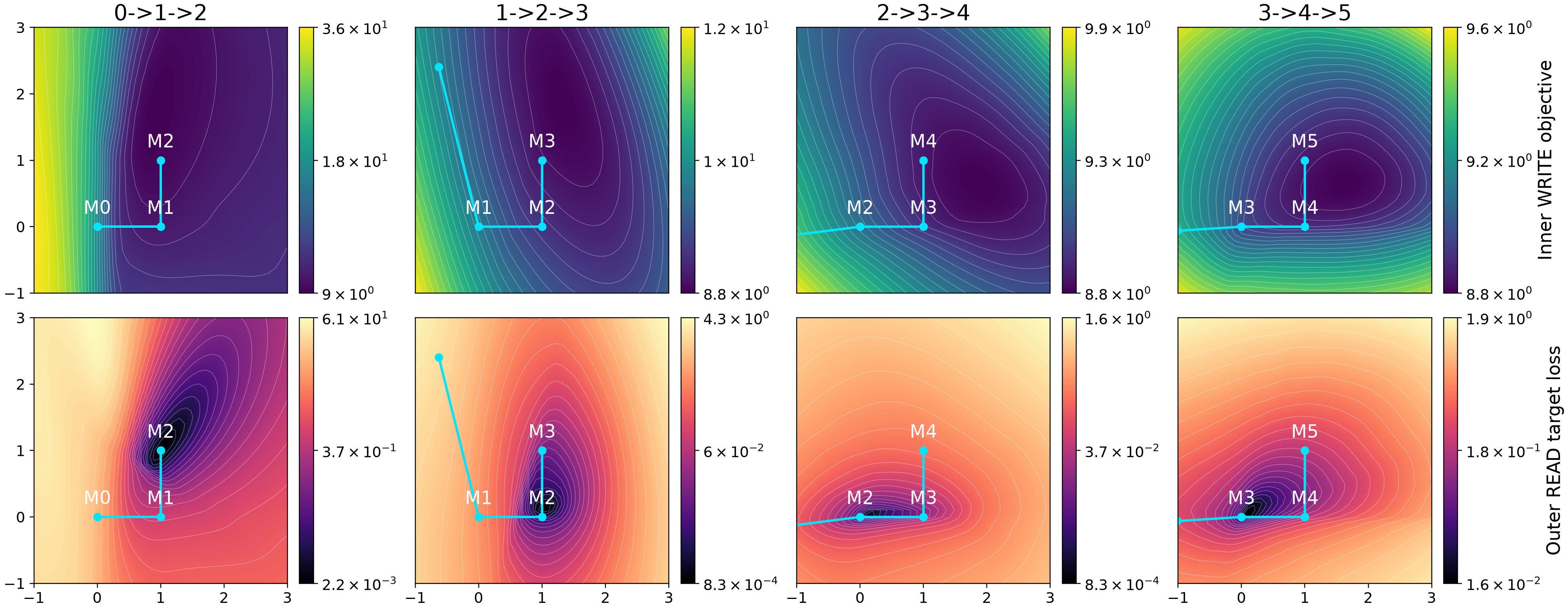}
        \end{minipage}
        \\[\medskipamount]
        (b) &
        \begin{minipage}[c]{0.7\linewidth}
            \includegraphics[width=\linewidth]{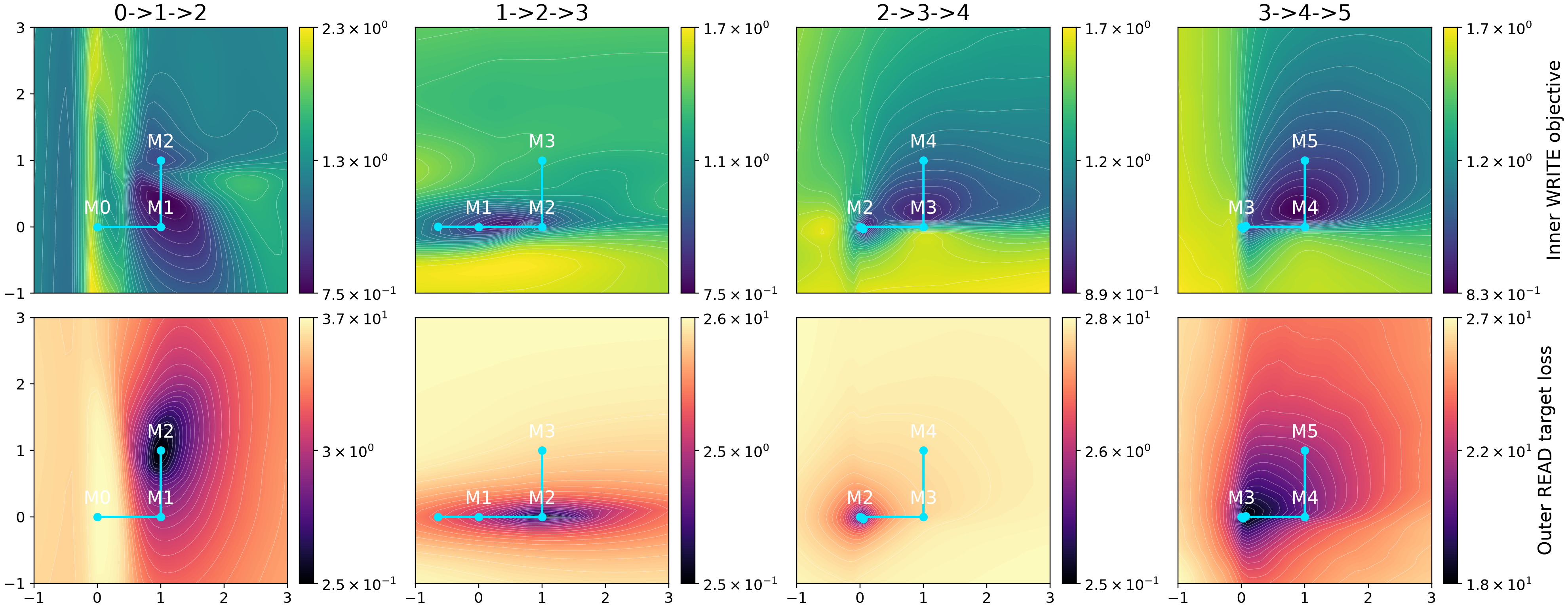}
        \end{minipage}
        \\[\medskipamount]
        (c) &
        \begin{minipage}[c]{0.7\linewidth}
            \includegraphics[width=\linewidth]{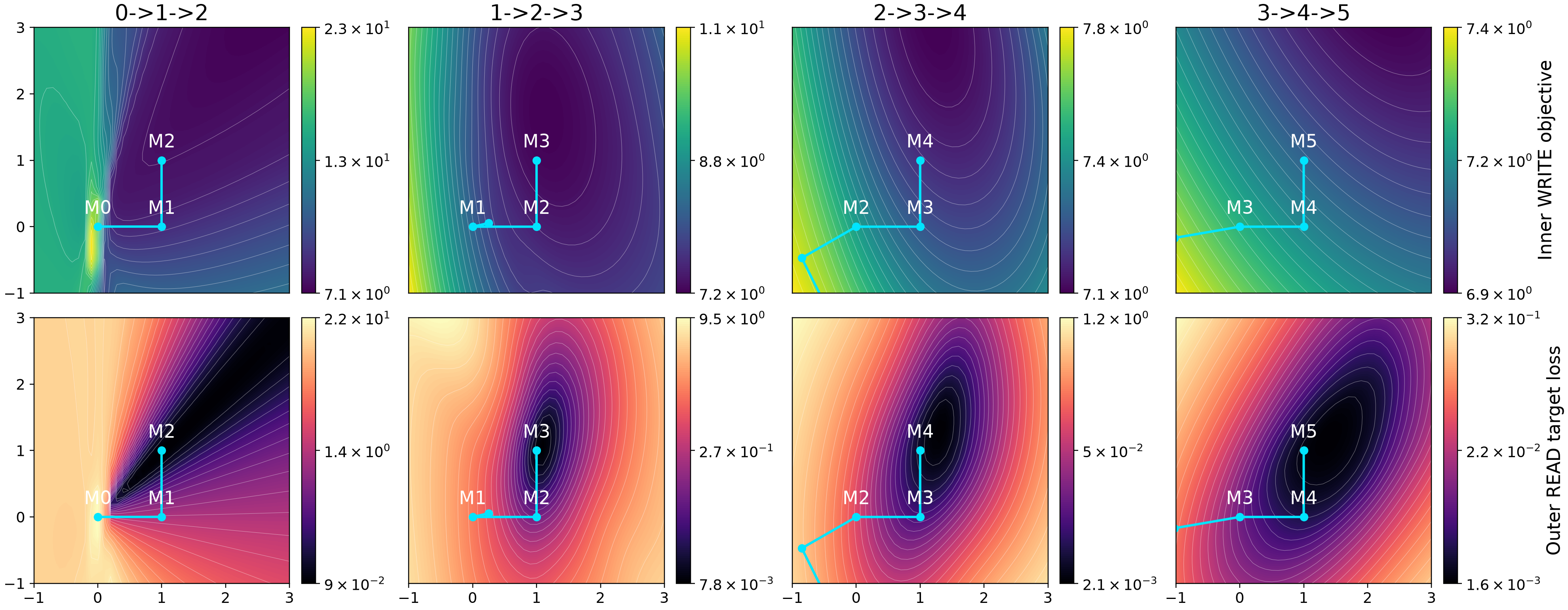}
        \end{minipage}
    \end{tabular}
    \caption{Two-dimensional slices of the memory-writing objective and downstream prediction loss on MQAR: (a) \gradmem, (b) \method, and (c) \method with sampled write steps and learning rates. Mean cosine similarities between the gradients of the two objectives are 0.653, 0.462, and 0.632, respectively. Additional analysis is provided in Appendix~\ref{sec:app_b}.}
    \label{fig:n64_landscapes_main}
\end{figure}

To examine how these training choices affect inner optimization, we visualize the \writephase objective and \readphase loss along memory trajectories. For each pair of consecutive \writephase updates, we construct a two-dimensional slice by independently scaling the two update vectors. The coordinate axes therefore represent coefficients applied to memory updates.
Figure~\ref{fig:n64_landscapes_main} shows these slices for \gradmem and \method with and without sampling. In the displayed planes, \gradmem and sampling exhibit smoother, basin-like structures, whereas the \writephase-energy contours of unmodified \method are more irregular. For the models trained with $K=2$, the trajectory reaches a low-\readphase-loss region after two updates, but subsequent updates move away from that region. Sampling instead continues to reduce \readphase loss through $K=5$. Nevertheless, the low-energy and low-\readphase-loss regions do not fully coincide across the displayed slices.
Additional landscape and trajectory analyses are provided in Appendix~\ref{sec:app_b}.

% \vspace{-1em}
\vspace{-2em}

% \vspace{-0.3em}
\section{Conclusion}
\vspace{-0.3em}

We introduced \method, which learns a query-independent energy for writing context into memory at test time. On MQAR, it achieves near-perfect token accuracy with up to 32 key--value pairs, but trails reconstruction-based \gradmem at 64 pairs under fixed-step training. Sampling WRITE steps and learning rates during training allows downstream prediction loss to continue decreasing through five test-time updates, beyond the trained step range. In the analyzed two-dimensional slices, this variant has smoother energy surfaces and higher gradient alignment with downstream loss than fixed-step \method, although low-energy and low-loss regions do not fully coincide.

\paragraph{Limitations and Future Work} Our experiments are limited to small models trained from scratch on synthetic MQAR with context lengths of at most 128 tokens. Generalization to pretrained models, natural language, and longer contexts remains untested and is left for future work.
Two further questions remain open: whether \writephase can be guaranteed to converge, and whether each energy-descent step can be guaranteed to reduce \readphase loss.

\bibliographystyle{plainnat}
\bibliography{refs}

\newpage
\appendix
\section{Architecture and Experiment Details}
\label{sec:app_a}

For the main MQAR comparison and all N64 training variants, we use a context length curriculum to train our models. All experiments use AdamW with outer learning rate $10^{-4}$ and batch size 64. Table~\ref{tab:kv_retrieval} compares trained WRITE $K\in\{1,2,5\}$; it is not a sweep of extra inference steps on one $K=1$ checkpoint. Architecture, initialization, and curricula are given in Table~\ref{tab:all_hyperparams}; data and training variants are detailed in Tables~\ref{tab:training_details} and~\ref{tab:shaping_details}. We tune the inner learning rate $\alpha \in [0.04,\,5.0]$. We observe that model performance does not depend strongly on its value, as long as it is in a reasonable range. We perform a small search over $\alpha$ and report the scores for the best setup for each $K$, but we do not tune $\alpha$ exhaustively in every experiment. We also augment reconstruction-based GradMem with separate prediction heads (output embeddings) for the WRITE and READ phases. We backpropagate through the unrolled WRITE optimization fully, enabling full second-order model-agnostic meta-learning, except for the sampling variant, where only $K_\text{eval}=2$ last updates are used for computing gradients from the outer loss.

Within Table~\ref{tab:kv_retrieval}, intermediate READ supervision is used only for \method at $K=5$. The additional N64, $K=2$ comparison also includes an iREAD variant (Section~\ref{sec:memory_landscape}). Intermediate memories are evaluated with the same supervised READ objective as the final memory. The harmonic auxiliary term is defined in Section~\ref{sec:memory_landscape} and has coefficient $0.1$. This changes the meta-training objective for that entry, while inference-time WRITE still uses only context and memory.

\begin{table*}[htbp]
\centering
\caption{\textbf{Architecture and baseline hyperparameters.} ``--'' indicates the parameter is not applicable. All transformer-based models for multi-query associative recall (MQAR) use 4 layers, hidden size 256, 4 attention heads. State sizes count stored floats after context removal, not peak WRITE memory. For Mamba, the entry in the $d_{\mathrm{mem}}$ column denotes state\_size rather than a memory-vector dimension. $K$ denotes the number of WRITE gradient steps (\method, \gradmem). $\alpha$ is the inner learning rate.}
\label{tab:all_hyperparams}
\small
\setlength{\tabcolsep}{4pt}
\renewcommand{\arraystretch}{1.15}
\resizebox{\linewidth}{!}{%
\begin{tabular}{llcccccccclc}
\toprule
\textbf{Task} & \textbf{Model} & \shortstack{\textbf{Base}\\\textbf{LM}} & \textbf{Layers} & \shortstack{\textbf{Hidden}\\\textbf{dim.}} & \textbf{Heads} & \shortstack{\textbf{Memory}\\\textbf{tokens} $m$} & $d_{\mathrm{mem}}$ & $K$ & $\alpha$ & \shortstack{\textbf{Initialization,}\\\textbf{curriculum}} & \shortstack{\textbf{Stored}\\\textbf{floats}} \\
\midrule
 
\multirow{6}{*}{MQAR}
 & Transformer   & Llama  & 4 & 256 & 4 & --  & --  & --    & --   & \shortstack[l]{Random,\\32--64 pairs} & --\\
 & Mamba                    & Mamba& 4 & 256 & -- & --  & 16  & --    & --   & \shortstack[l]{Random,\\32--64 pairs} & 40,960\\ 
 & GradMem                  & Llama  & 4 & 256 & 4 & 8   & 256 & $1,2,5$  & $[0.04, 5]$ & \shortstack[l]{Random,\\16--32--64 pairs} & 2,048\\
  & EnergyGradMem                  & Llama  & 4 & 256 & 4 & 8   & 256 & $1,2,5$  & $[0.04, 5]$ & \shortstack[l]{Random,\\16--32--64 pairs} & 2,048\\
 
\bottomrule
\end{tabular}
}
\end{table*}

\begin{table}[H]
\centering
\caption{MQAR data and additional training settings}
\label{tab:training_details}
\small
\renewcommand{\arraystretch}{1.12}
\begin{tabular}{p{0.34\linewidth}p{0.60\linewidth}}
\toprule
\textbf{Setting} & \textbf{Value or protocol} \\
\midrule
Key / value vocabulary & 8,192 symbols each \\
Context construction & $N$ distinct one-token key--value pairs; no filler tokens \\
Query construction & Each key queried once, in uniformly sampled order \\
Context lengths & $N\in\{8,16,32,64\}$ pairs; $2N$ context tokens \\
Main-table replication & 3 runs; mean and standard deviation \\
Optimizer & AdamW \\
Outer learning rate & $10^{-4}$ \\
Batch size & 64 \\
WRITE differentiation & Full second-order unroll (last two updates for sampling). \\
GradMem prediction heads & Separate output embeddings for WRITE and READ \\
\bottomrule
\end{tabular}
\end{table}

\begin{table}[H]
\centering
\caption{Energy-shaping settings. The N8 experiment fine-tunes an existing EGM checkpoint for 20,000 steps on the same N8 data; the N64, $K=2$ shaping variant is initialized with an N32 EGM checkpoint.}
\label{tab:shaping_details}
\small
\renewcommand{\arraystretch}{1.12}
\begin{tabular}{p{0.34\linewidth}p{0.60\linewidth}}
\toprule
\textbf{Setting} & \textbf{Value or procedure} \\
\midrule
N8 training procedure & 20,000 fine-tuning steps on an existing EGM checkpoint \\
N64 training procedure & N32 $K=2$ EGM checkpoints used as the initialization \\
Positive memory & Written memory, with stop-gradient for shaping targets \\
Negative memories & Batch permutation; matched/mismatched interpolation; random directions at matched distance from $\mathcal{M}_0$ \\
Interpolation coefficient & $0.75$ \\
Ranking margin & $\gamma=0.1$ \\
Ranking temperature & $\tau=1.0$ \\
Ranking-loss coefficient & $0.01$ \\
Anchor-loss coefficient & $0.001$ \\
Shaping objective & $\mathcal{L}_{\mathrm{read}}+0.01\mathcal{L}_{\mathrm{rank}}+0.001\mathcal{L}_{\mathrm{anchor}}$ \\
\bottomrule
\end{tabular}
\end{table}

\subsection{Meta-Training Cost of Second-Order WRITE Updates}
\label{app:double_bwd_cost}

Backpropagation through \writephase steps during training is computationally expensive.

Let $F = F_{\text{lin}} + F_{\text{attn}}$ denote the FLOPs of a single forward pass over the context sequence (with prefix memory prepended), split into linear projections ($F_{\text{lin}}$) and attention matrix multiplications ($F_{\text{attn}}$).

\paragraph{Inner step ($c_1$).}
During an inner WRITE update, model weights are frozen and gradients are computed only with respect to the memory state $M_k$. For linear layers ($Y = XW$), reverse-mode AD computes only the input gradient $G_X = G_Y W^\top$ ($1F_{\text{lin}}$) and skips the weight gradient $G_W$. For attention matrix multiplications ($QK^\top$ and $AV$), both operands are activations that depend on $M_k$, so the inner backward pass requires both operand gradients ($2F_{\text{attn}}$). A single inner step therefore costs $c_1 \approx 2F_{\text{lin}} + 3F_{\text{attn}}$.

\paragraph{Second-order differentiation through \writephase ($c_2$).}
When meta-gradients are propagated through the inner update (\texttt{create\_graph=True}), the outer backward pass differentiates through the inner forward and inner backward graphs with respect to both $M_k$ and the model weights $\theta$. Each matrix multiplication recorded in the inner step ($2$ per linear layer, $3$ per attention matmul) requires $2$ backward matrix multiplications during the outer backward pass, resulting in a second-order update cost of $c_2=4F_{\text{lin}} + 6F_{\text{attn}}$ .

\paragraph{Reducing the cost of training \method with $K$ sampling.}
Fixed-$K=2$ training performs $2$ second-order WRITE steps per iteration ($2c_1+2c_2$). With $K \sim \mathrm{Uniform}\{1,2,3,4\}$, we restrict second-order backpropagation to at most the last two updates. Under this condition, each iteration averages $\frac{1+2+2+2}{4} = 1.75$ outer gradient steps involving a full second-order graph and $\frac{0+0+1+2}{4} = 0.75$ inner steps which are detached from the graph. The ratio of expected WRITE compute is therefore
\[
\frac{1.75\,(c_1+c_2) + 0.75\,c_1}{2\,(c_1+c_2)},
\]
which equals $1$ under our assumptions for the approximate forward/backward/second-order backward cost. Moreover, because at most two inner updates are retained in the autograd graph, peak activation memory matches fixed-$K=2$ training. This means that under a matched amount of iterations \method requires the same amount of compute with or without sampling. We finetune both variants for $5\times10^5$ steps, so the performance gains of sampling cannot be attributed to an increased amount of compute. For comparison, \method trained with $K=5$ and full second-order differentiation requires $2.5\times$ the amount of FLOPs with the same number of training iterations.

% In order to mitigate increases in train-time compute that would arise from backpropagating through all \writephase steps under sampled K, we limit backpropagation to only the last 2 steps.

\section{Loss Landscape Exploration for Energy and Cross-Entropy}
\label{sec:app_b}

We apply our additional losses introduced in Section~\ref{sec:memory_landscape} to \method to try and improve its score on 64 context pairs with $K=2$. Results of that training can be found in Table~\ref{tab:losses_results}.

\begin{figure}[H]
    \centering
    \includegraphics[width=0.7\linewidth]{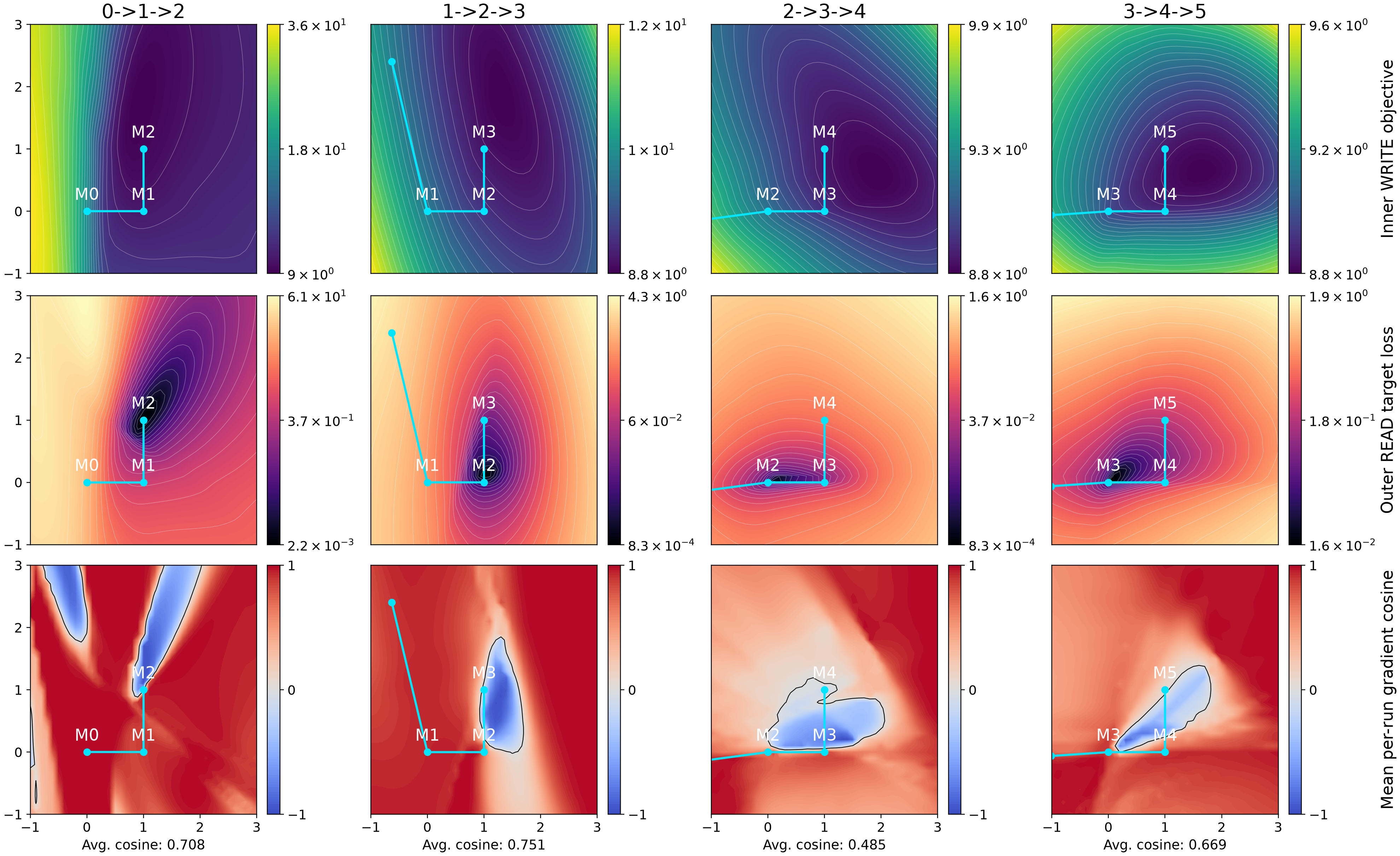}
    \caption{Inner/outer loss landscapes and the cosine alignments of their gradients for \gradmem.}
    \label{fig:gradmem_landscape}
\end{figure}

\begin{figure}[H]
    \centering
    \includegraphics[width=0.7\linewidth]{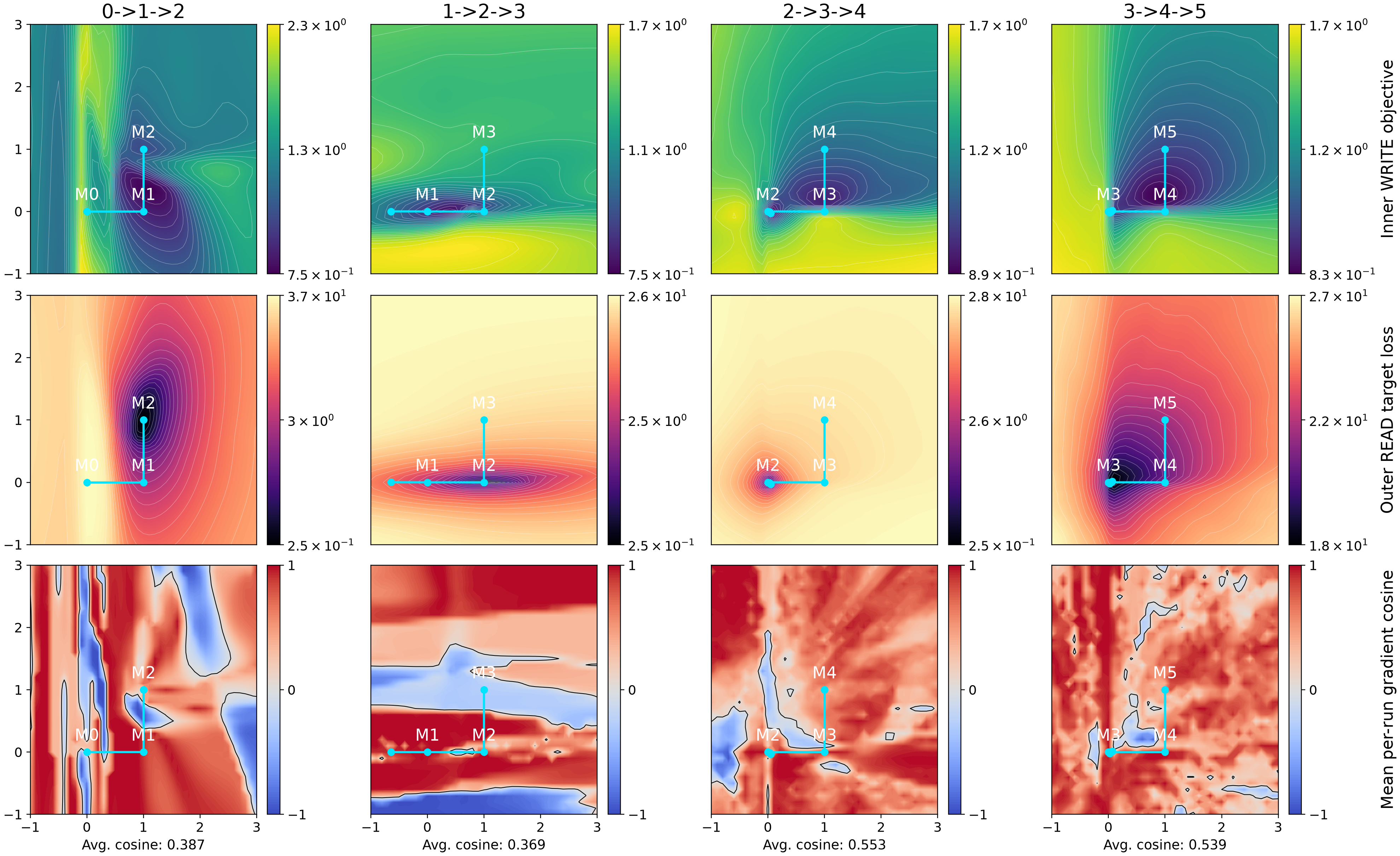}
    \caption{Inner/outer loss landscapes and the cosine alignments of their gradients for \method.}
    \label{fig:egm_landscape}
\end{figure}

\begin{figure}[H]
    \centering
    \includegraphics[width=0.7\linewidth]{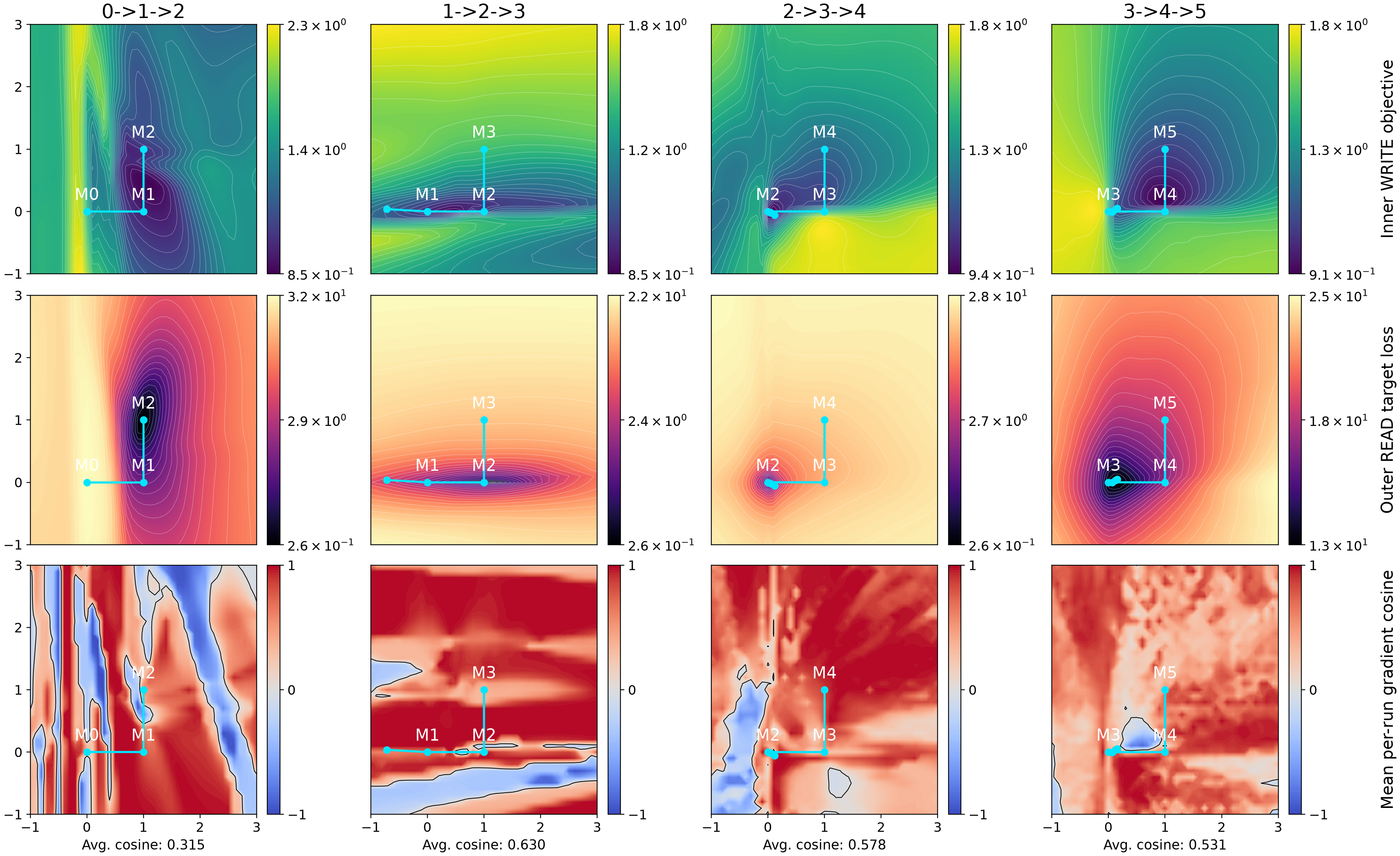}
    \caption{Inner/outer loss landscapes and the cosine alignments of their gradients for \method + iREAD.}
    \label{fig:iread_landscape}
\end{figure}

\begin{figure}[H]
    \centering
    \includegraphics[width=0.7\linewidth]{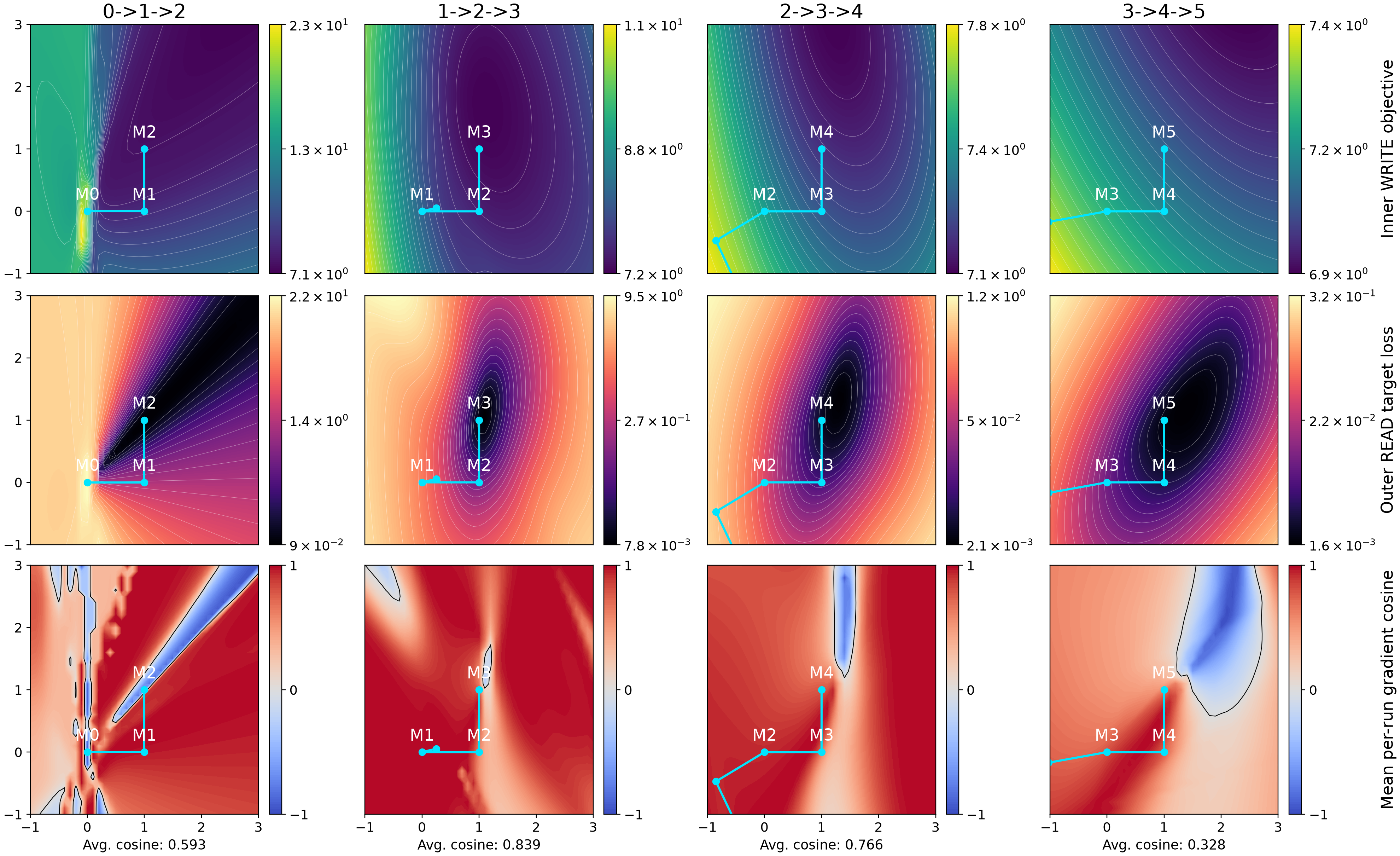}
    \caption{Inner/outer loss landscapes and the cosine alignments of their gradients for \method + Sampling.}
    \label{fig:sampling_landscape}
\end{figure}

\begin{figure}[H]
    \centering
    \includegraphics[width=0.7\linewidth]{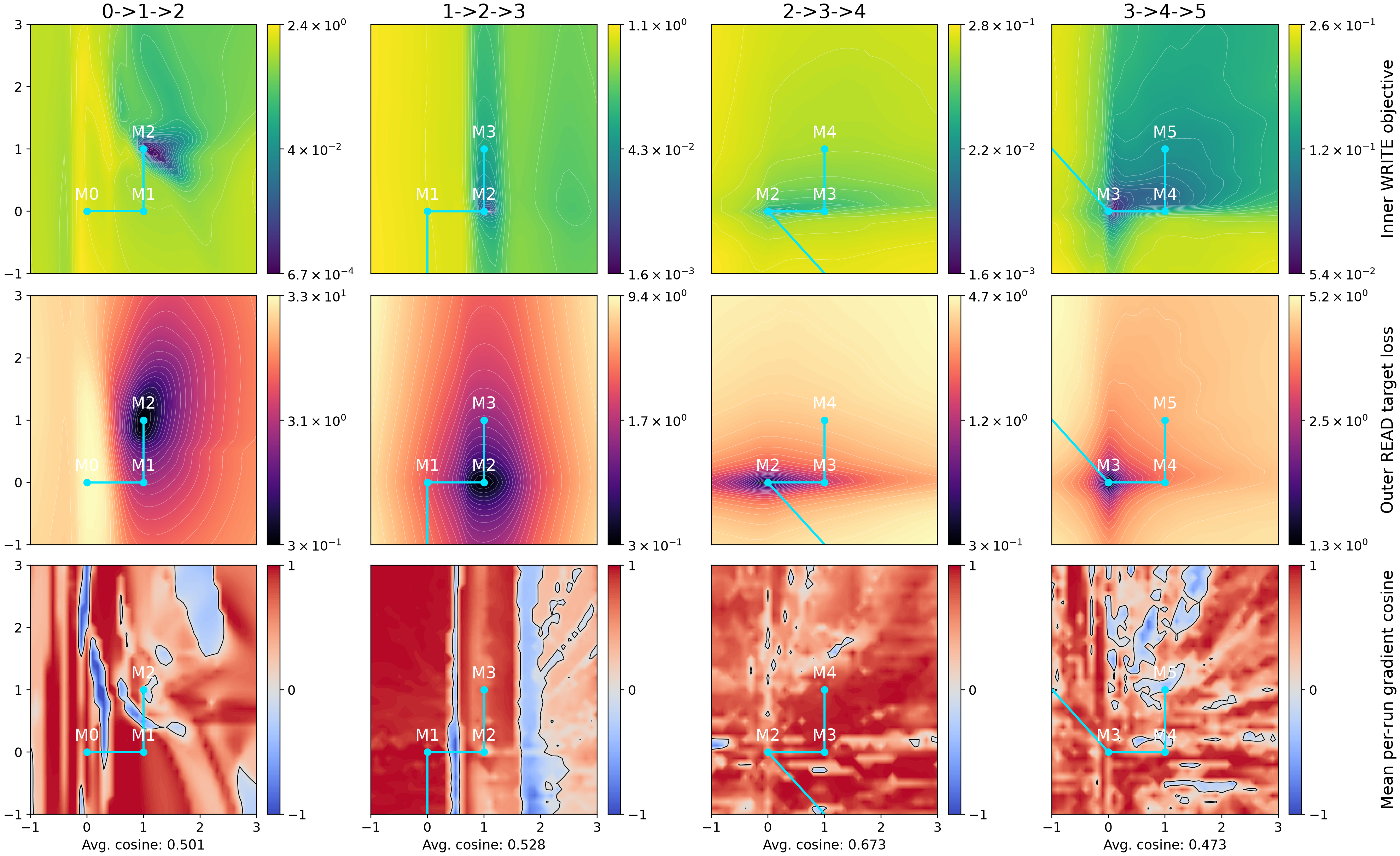}
    \caption{Inner/outer loss landscapes and the cosine alignments of their gradients for \method + Shaping.}
    \label{fig:shaping_landscape}
\end{figure}

To analyze the effects of additional losses on inner energy we construct a two-dimensional slice from the two actual updates of a model trained with $K=2$. With $\Delta_0=\mathcal{M}_1-\mathcal{M}_0$ and $\Delta_1=\mathcal{M}_2-\mathcal{M}_1$, points are
\[
    \mathcal{M}(a,b)=\mathcal{M}_0+a\Delta_0+b\Delta_1,
    \qquad (a,b)\in[-1,3]^2.
\]
Thus, the three trajectory states have coordinates $(0,0)$, $(1,0)$, and $(1,1)$. The basis vectors can differ in norm and need not be orthogonal. Each checkpoint defines its own slice, so coordinate distances and apparent shapes are not directly comparable as Euclidean memory-space geometry. Figures~\ref{fig:gradmem_landscape},~\ref{fig:egm_landscape},~\ref{fig:iread_landscape},~\ref{fig:sampling_landscape},~\ref{fig:shaping_landscape} show these landscapes for \gradmem, \method, iREAD, sampling and shaping, respectively, on $64$ key--value pairs and evaluated on $K=2$ (with the exception of sampling for \method, which was trained to up to $K=4$).

For gradients with respect to memory, we define the alignment between two corresponding points on the inner and outer loss landscapes as
\[
    \frac{\langle\nabla_{\mathcal{M}}\mathcal{L}_{\mathrm{inner}},
    \nabla_{\mathcal{M}}\mathcal{L}_{\mathrm{read}}\rangle_F}
    {\|\nabla_{\mathcal{M}}\mathcal{L}_{\mathrm{inner}}\|_F
    \|\nabla_{\mathcal{M}}\mathcal{L}_{\mathrm{read}}\|_F}.
\]
Positive alignment corresponds to first-order improvements in the READ loss under a sufficiently small negative inner-gradient step, and we observe that better-aligned landscapes are more likely to correspond to better downstream model performance. Importantly, gradients for which cosine alignment is measured are computed at a fixed memory state, distinct from meta-gradients obtained from differentiating through the unrolled updates.

\vspace{-1em}
\vspace{-1em}

\FloatBarrier
\subsection{Test-time \texorpdfstring{$K$}{K} Extrapolation}
\label{sec:k_extrapolation}

\begin{figure}
    \centering
    \begin{subfigure}{\linewidth}
        \centering
        \includegraphics[width=\linewidth]{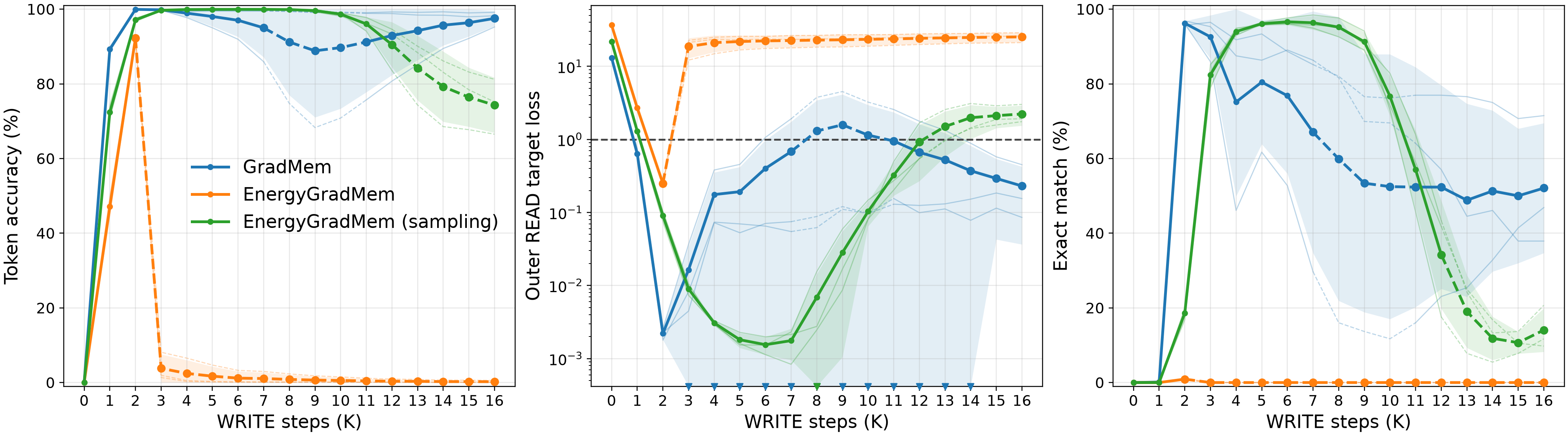}
        \caption{Token accuracy, outer loss and Exact Match for \gradmem and \method trained on $N=64$ $K=2$ and \method + sampling trained with $K\sim\mathrm{Uniform}\{1,2,3,4\}$ with different test-time $K$ values. GradMem achieves its highest EM at K=2 with 94.3$\pm$1.0}
        \label{fig:first}
    \end{subfigure}

    \medskip

    \begin{subfigure}{\linewidth}
        \centering
        \includegraphics[width=0.66\linewidth]{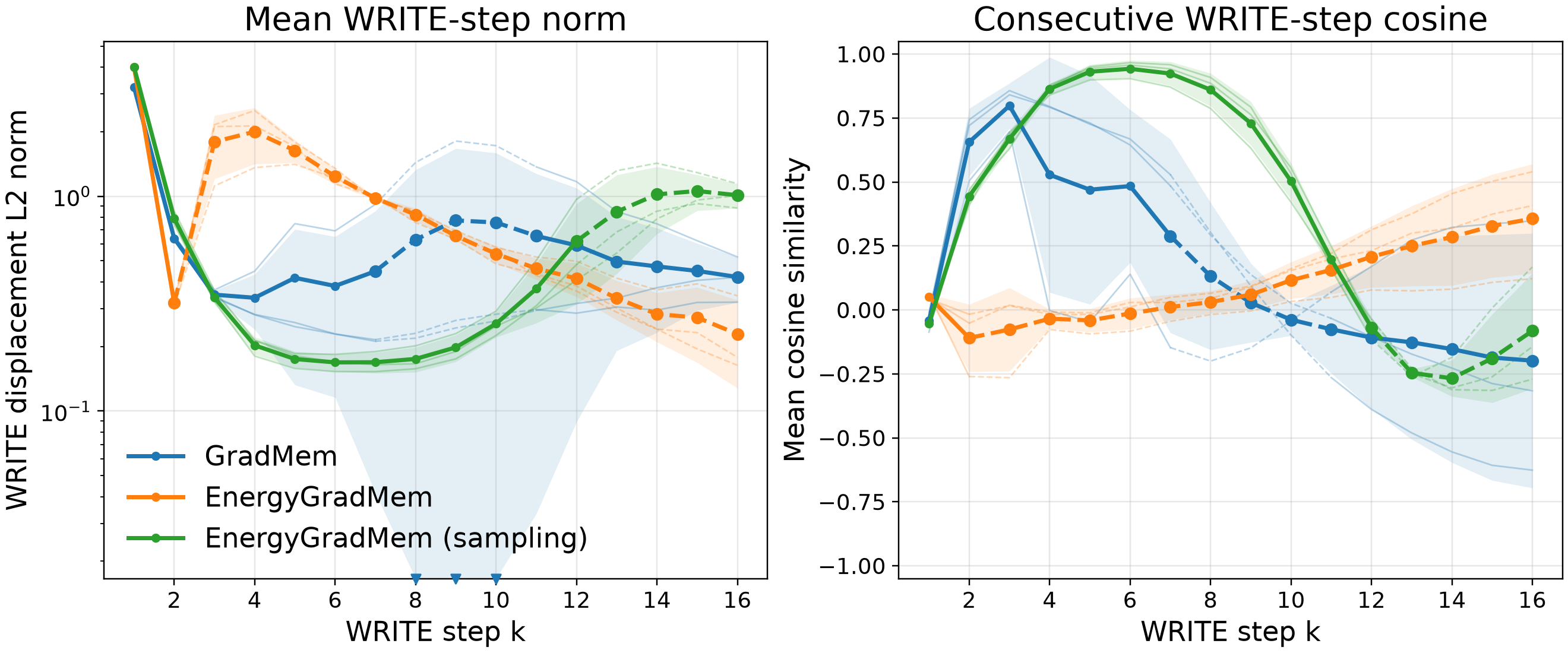}
        \caption{WRITE-step norms (left) and cosines between consecutive steps (right) for \gradmem, \method and \method + sampling, using three seeds each.}
        \label{fig:second}
    \end{subfigure}

    \caption{Outer performance (a) and inner-update (b) statistics. Dashed lines are used for regions of extrapolation where performance on the outer task is subpar (outer \readphase loss over $1.0$).}
    \label{fig:stats_analysis}
\end{figure}

During further optimization beyond training-time $K$, \gradmem and \method begin to deteriorate in quality, while sampling continues to improve the overall Exact Match, achieving the highest score of $96.9 \pm 0.5$ with $K=6$ compared to \gradmem's highest EM of $94.3\pm 1.0$ at $K=2$, as used during training.

To distinguish update magnitude from directional persistence, we measure the L2 norm of the WRITE step and the cosine between consecutive steps on the same context:
\[
    \Delta_k=\operatorname{vec}(\mathcal{M}_k-\mathcal{M}_{k-1}),
    \qquad
    c_k=\frac{\langle\Delta_k,\Delta_{k+1}\rangle}
    {\lVert\Delta_k\rVert_2\lVert\Delta_{k+1}\rVert_2}.
\]

Sampling has strongly positive mean consecutive-step cosines around $K=4$--$8$, while its step norms remain relatively small and change slowly before increasing at later steps. This interval overlaps the low \readphase-loss and high-EM region in Figure~\ref{fig:stats_analysis}. At larger \writephase $K$ values, its mean cosine declines and eventually becomes negative as task quality deteriorates. GradMem loses strong positive mean alignment earlier, corresponding to an increase in its outer loss; ordinary EGM has mean cosines near zero over the early inner steps, which later grow as the trajectory enters an uninterpretable region on the outer loss landscape with a high \readphase loss.

\section{Context-Length Extrapolation from N8 to N16}
\label{sec:extrapolation}

\begin{figure}
    \centering
    \begin{tabular}{@{}c@{\hspace{0.01\linewidth}}c@{}}
        (a) &
        \begin{minipage}[c]{0.95\linewidth}
            \includegraphics[width=\linewidth]{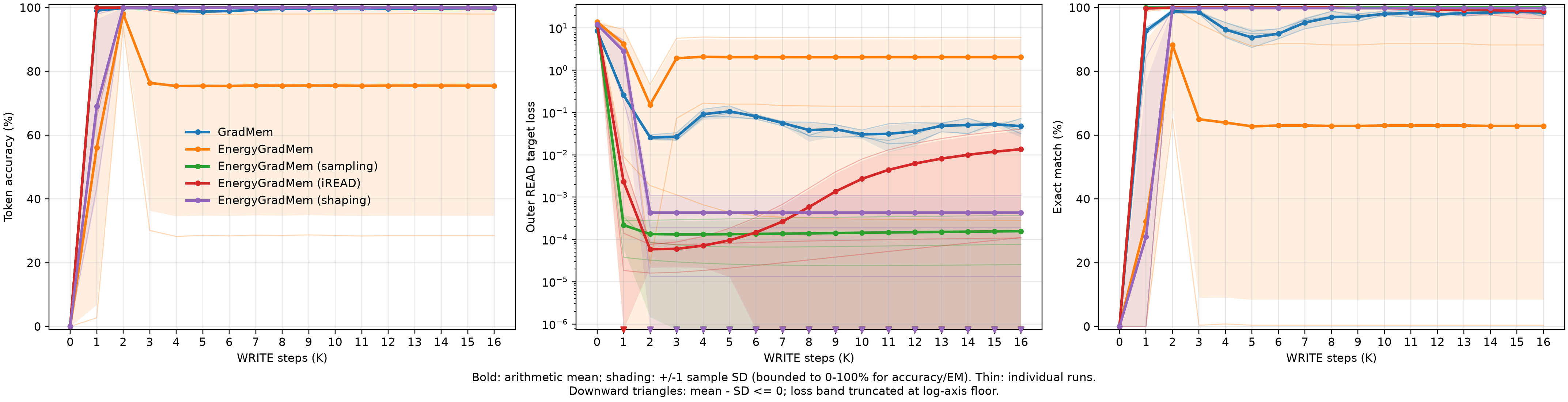}
        \end{minipage}
        \\[\medskipamount]
        (b) &
        \begin{minipage}[c]{0.95\linewidth}
            \includegraphics[width=\linewidth]{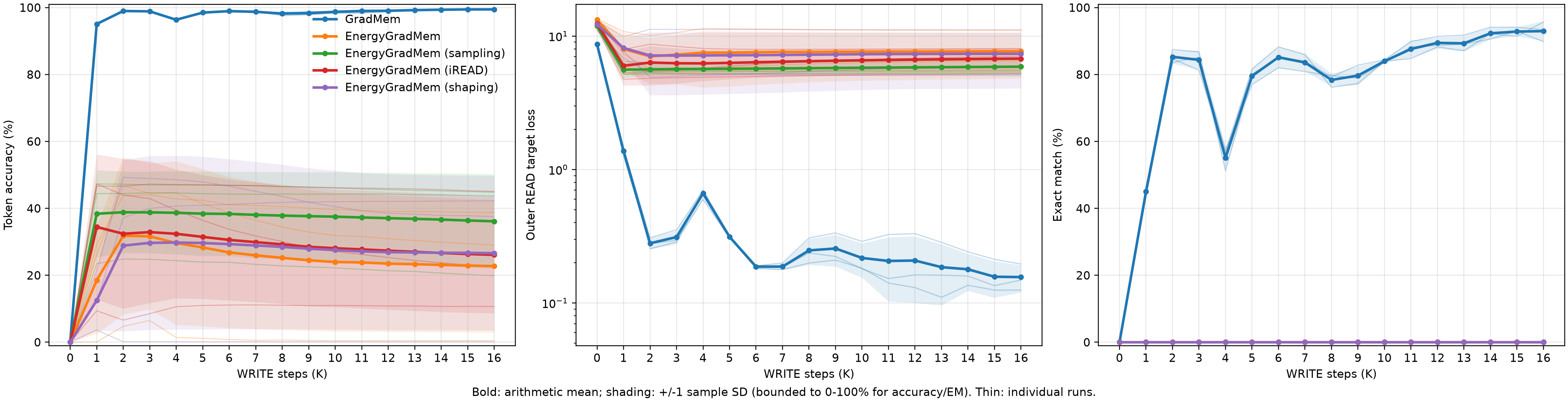}
        \end{minipage}
    \end{tabular}
    \caption{Models trained on eight key--value pairs are evaluated on eight pairs (a) and sixteen pairs (b). The horizontal axis varies the number of evaluation WRITE steps for checkpoints trained with $K=2$ (except for sampling, trained with $K\sim\mathrm{Uniform}\{1,2,3,4\}$ and only the last 2 inner updates in the second-order graph. }
    \label{fig:n8_n16_extrapolation}
\end{figure}

We test context length extrapolation in the proposed variants of \method by evaluating models trained on $N=8$ pairs (16 context tokens) on $N=16$ pairs (32 context tokens), without training on the longer contexts. Figure~\ref{fig:n8_n16_extrapolation} compares the initial checkpoints and \method fine-tunes at both lengths. At $K=2$, the reported \method token accuracy on N16 rises from approximately $30\%$ at the initial checkpoint to almost $40\%$ after post-training the checkpoint with sampled $K$ and inner learning rates. The \gradmem curves remain close to perfect recall at both lengths.

The initial N8 \method checkpoint also loses accuracy when evaluated beyond the two WRITE steps it encountered during training, falling to approximately $75\%$ on N8 at $K\ge3$. The additional-loss checkpoints maintain near-perfect N8 accuracy over this range. On N16, all \method variants peak near $K=2$ and decline with further WRITE steps, although the sampling setup retains higher accuracy.

\section{Analyzing Local-Memory Perturbations}
\label{sec:oracle_search}

\begin{figure}[!ht]
    \centering
    \includegraphics[width=\linewidth]{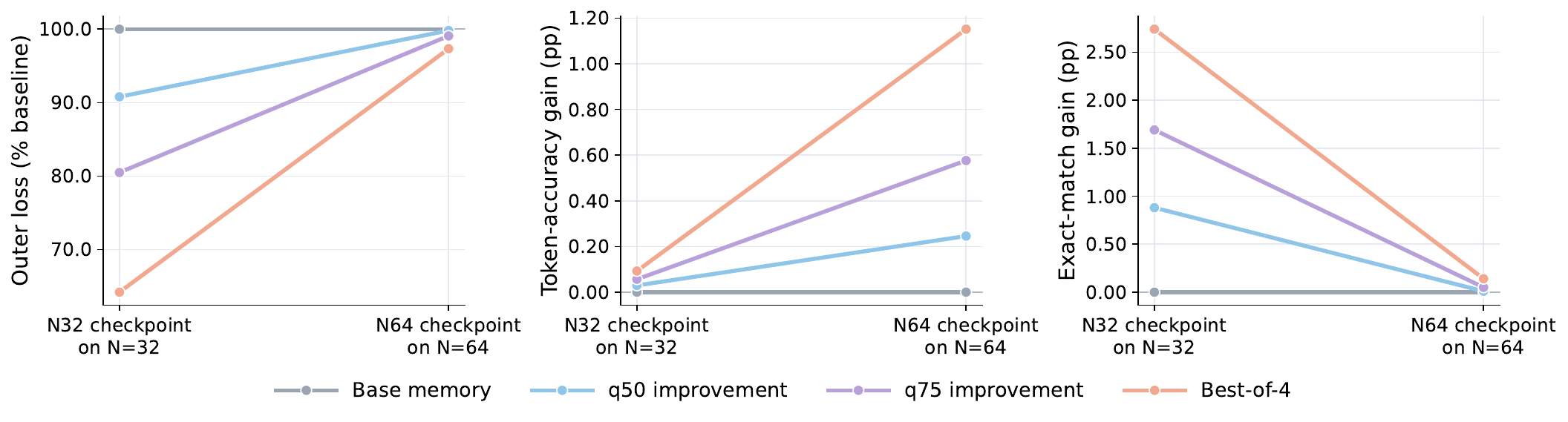}
    \caption{Oracle best-of-four perturbation diagnostic for N32 and N64 \method checkpoints with $K=2$. Lower is better for relative READ loss (left); higher is better for accuracy and EM gains in percentage points (middle and right). The q50/q75 labels denote improvement percentiles. Candidate selection uses target-dependent READ loss.}
    \label{fig:mem_search}
\end{figure}

\paragraph{Oracle diagnostic.}
We probe the landscape around memories produced by \method's WRITE process by perturbing a memory written for a specific context and estimating the downstream loss of that perturbed memory. We observe that even a few random perturbations of the memory state can produce a better state for downstream use on the MQAR task. At the final write step $k$, we sample four perturbations of $\mathcal{M}_k$. Each candidate preserves the Frobenius norm $\lVert \mathcal{M}_k\rVert_F$ via renormalization, with the perturbation scale controlled by
\begin{equation}
\label{eq:search-radius}
    r_k
    =
    0.25\,\lVert \mathcal{M}_k-\mathcal{M}_{k-1}\rVert_F.
\end{equation}
We evaluate each candidate using the outer READ loss and select the best of the four perturbations. Figure~\ref{fig:mem_search} compares this selection with the unperturbed checkpoint memory. The left panel reports READ loss as a percentage of baseline loss $\mathcal{L}_{\mathrm{candidate}}/\mathcal{L}_{\mathrm{base}}$; the other panels report absolute token-accuracy and EM gains in percentage points.

The reported best-of-four selection yields over $2.5$ percentage points of EM gain on N32 and over $1$ percentage point of token-accuracy gain on N64. This shows that the sampled neighborhoods contain memories with better READ loss than the WRITE endpoint. 

\end{document}